\documentclass[11pt]{article}
\usepackage[preprint]{acl}
\usepackage{times}
\usepackage{latexsym}
\usepackage[T1]{fontenc}
\usepackage[utf8]{inputenc}
\usepackage{microtype}
\usepackage{graphicx}
\usepackage{amsmath,amssymb}
\usepackage{booktabs}
\usepackage{placeins}
\graphicspath{{figures/}}
\title{Predicting Japanese Reading Behavior with 105 N-gram Models and Four Neural Language Models: Training Data, Perplexity, and Reading Stage}
\author{Masayuki Asahara\\
National Institute for Japanese Language and Linguistics\\
\texttt{masayu-a@ninjal.ac.jp}}
\begin{document}
\maketitle
\begin{abstract}
Does a language model that predicts the next word more accurately also predict how people read more accurately? I investigate this question using eye movements from 29 readers of 64 Japanese newspaper articles. First, I train 105 n-gram language models by varying the length of the context, the amount of training data, and the sample of training documents. Increasing the amount of training data generally improves both perplexity and prediction of reading behavior. Among models trained with the same amount of data and context length, however, the association is much weaker; the evidence does not establish a reversal. Second, I compare five full-data n-gram models with four contemporary neural language models on the same 40,769 reading observations. On unseen articles, n-grams predict first-fixation time better in 11 of 20 paired comparisons supported by simultaneous intervals, whereas differences in first-pass time, total dwell time, and revisits are less clear. Third, I calculate surprisal from the order in which each reader has encountered text. Adding this predictor improves held-out first-pass prediction for all four neural models. The results distinguish the roles of training conditions, reading stage, and the textual context encountered by individual readers.
\end{abstract}

\section{Introduction}

Imagine reading a newspaper sentence that begins with \emph{The government announced a new}. The next word could be \emph{policy}, \emph{plan}, or something unexpected. A reader does not have to consciously guess the next word, but their expectations can influence how quickly they recognize it. When a word is less expected, readers often spend longer looking at it. Surprisal theory explains this relationship using the probability of an upcoming linguistic unit \citep{hale2001,levy2008,smithlevy2013,wilcox2023testing}.

A language model (LM) also assigns probabilities to upcoming units of text. One common evaluation measure, perplexity, becomes smaller as the model assigns higher probabilities to the actual continuations. This raises a question: if a model becomes better at predicting text, does it also become better at predicting where a person reads slowly?

There is evidence for both answers. Models with lower perplexity often predict human reading times better \citep{goodkind2018,wilcox2023quality}. But in Japanese, \citet{kuribayashi2021} found that this relationship did not always hold for n-gram models. Studies of neural LMs have also found cases where larger models or longer training improve text prediction while worsening reading-time prediction \citep{ohschuler2023tacl,ohschuler2023tokens,oh2024frequency,aoyama2025}.

A useful way to investigate this puzzle is to distinguish two ways of improving perplexity. Suppose we train a model on twice as many documents. Its perplexity may decrease because it has learned from more examples. Now suppose that we train two models on the same number of documents, but select different documents for each. One may have lower perplexity because its training examples are better suited to the test text. Both comparisons involve perplexity, but the changes in the models are different. We can examine them separately by varying the amount of data and the sample of data systematically.

We also need to distinguish different parts of the reading process. Looking at a phrase for the first time, finishing the first pass over it, and returning to it later are different behaviors. A model may predict the first look well even if it is less useful for predicting rereading.

This study uses a single set of Japanese eye-tracking data to answer three questions.
\begin{enumerate}
\item \textbf{Training data.} Does lower perplexity predict human reading better when we increase the amount of training data? Does the same association appear when only the sample of training documents changes? I train 105 n-gram models to compare these conditions.
\item \textbf{Reading stage and model family.} How well do the resulting n-grams and four contemporary neural LMs predict different eye-movement measures? I fit the same statistical model to the same human observations and test it on articles excluded from fitting.
\item \textbf{Reader-specific context.} Can prediction improve if an LM receives the text that a person has actually encountered, instead of the entire written prefix? I examine this question by adding ScanPath Surprisal to ordinary Text Surprisal.
\end{enumerate}

The first question is the central experiment. The second places the controlled n-gram results in the context of contemporary LMs; the third examines an additional property of human reading.

\section{Background}

\subsection{Probability, surprisal, and perplexity}

Let $x_i$ be the $i$th token in a text and $x_{<i}$ the tokens before it. A causal language model assigns a conditional probability $P_m(x_i\mid x_{<i})$. Its surprisal is the negative logarithm of that probability:
\begin{equation}
S_m(x_i)=-\log P_m(x_i\mid x_{<i}).
\end{equation}
With the natural logarithm, a probability of $0.5$ corresponds to a surprisal of about $0.69$ nats, while a probability of $0.01$ corresponds to $4.61$ nats. An unexpected continuation has high surprisal. A common alternative uses the base-two logarithm and measures surprisal in bits.

Perplexity (PPL) summarizes surprisal over a text of $T$ tokens:
\begin{equation}
\mathrm{PPL}_m=\exp\left(\frac{1}{T}\sum_{i=1}^{T} S_m(x_i)\right).
\end{equation}
Lower perplexity means lower average surprisal on the tested text. Two models can have similar average surprisal while assigning quite different probabilities to individual words. The location of these differences matters when predicting human reading.

\subsection{Predicting text and reading behavior}

\citet{goodkind2018} and \citet{wilcox2023quality} compare LMs using \emph{psychometric predictive power} (PPP), the improvement in a statistical model of reading behavior when surprisal is added. Across a number of languages they find that better text prediction often accompanies better prediction of reading. This is called the quality--power relationship.

The relationship is not always monotonic. \citet{kuribayashi2021} observed that lower perplexity among Japanese n-grams did not always improve PPP. \citet{ohschuler2023tacl} found that larger neural LMs can fit reading times more poorly; \citet{ohschuler2023tokens} found that increasing the amount of training beyond an intermediate point can have a similar effect. Later work connects these patterns to rare-word prediction and changes during training \citep{oh2024frequency,aoyama2025}, including settings designed to minimize training-data leakage \citep{oh2025leakage}.

Other work changes the probability distribution rather than simply increasing training data or model size. Temperature scaling can improve reading-time prediction \citep{liu2024temperature}; optimizing for psychometric fit can worsen text prediction \citep{kiegeland2024}. Tokenization, prompts, and model-layer choice influence the result as well \citep{oh2025granularity,kuribayashi2024,kuribayashi2025}. These findings motivate comparisons that hold the tokenizer and model order fixed.

\subsection{Reading stages and linguistic structure}

An eye tracker records where people look and how long their eyes remain on a location. A fixation is an interval during which the eyes remain relatively still; a saccade moves the gaze from one location to another. Early measures such as the duration of the first fixation differ from the cumulative time spent reading and returning to a region \citep{rayner1998}. Scaling effects can differ across measures and languages \citep{devarda2023}; earlier neural-model layers can be useful for predicting faster reading responses \citep{kuribayashi2025,tsipidi2026}.

Two models with comparable perplexity may also distribute their surprisal differently across linguistic categories. One may predict noun phrases particularly well while another predicts verbal phrases well. Work on information density and syntactic structure motivates examining the distribution of surprisal, not just its mean \citep{meister2021,merkxfrank2021,yoshida2025,wang2025structure}. Section~\ref{sec:diagnostics} defines two measurements used to summarize these differences.

\subsection{The context available to readers}

An LM normally receives the text in written order, but readers skip regions and sometimes move backwards. \citet{mooneyho2026} calculate surprisal from reader-specific fixation histories and model the accessibility of previously read material, including memory degradation. I examine a simpler question: does the history of regions encountered before the target's first visit provide additional information about subsequent reading? Appendix~\ref{app:context} compares these two approaches.

\section{Eye-Tracking Data}
\label{sec:data}

The data come from 29 participants reading 64 articles from the Nikkei Newspaper Article Open Corpus \citep{NikkeiOpenCorpus}. Japanese text normally has no spaces marking word boundaries. For this reason, it is useful to divide a sentence into \emph{bunsetsu}, short grammatical phrases generally containing a content word and associated function words. For example, a Japanese expression consisting of a noun plus an object-marking particle forms a bunsetsu. This region-based approach also underlies BCCWJ-EyeTrack \citep{asahara2016,asahara2019bccwjeyetrack}. The present newspaper data are independent of that corpus. Naturalistic articles contain variation in vocabulary, syntax, and discourse \citep{futrell2018}.

\subsection{Four eye-movement measures}

All four measures concern the same target region. Consider a reader who initially looks at a region for 180 ms, makes a second fixation there for 120 ms, and moves elsewhere. Later, the reader returns for another 150 ms.
\begin{description}
\item[First fixation time (FFT):] The duration of the initial fixation in the region (180 ms).
\item[First-pass time (FPT):] The time spent on the initial pass through the region, before leaving it (300 ms).
\item[Total dwell time (TOTAL):] The cumulative fixation time in the region across the whole trial (450 ms).
\item[Revisit:] Whether the reader returns after leaving the region (1 in the example; 0 for no return). This is coded from positive second-pass time, or from $TOTAL>FPT$ when second-pass time is unavailable.
\end{description}
Thus FFT describes the first look, FPT the first encounter, and TOTAL both initial and subsequent reading. Revisit measures whether subsequent reading occurs rather than how long it lasts.

\subsection{Common analysis sample}

All comparisons use the same reading observations. I retain records with finite lexical, layout, and anchor-surprisal predictors, excluding bunsetsu containing punctuation or numerals and regions at either boundary of the original displayed-line group. The three durations must be positive and revisit defined. To reduce the influence of extreme durations, I exclude observations outside three standard deviations of the mean for any of the three durations, with the cutoffs computed before applying these restrictions.

The resulting sample comprises 40,769 observations of 3,496 distinct bunsetsu, with a revisit rate of 37.44\%. A frequency-covariate audit and the sample counts are documented in Appendix~\ref{app:sample-audit}. Table~\ref{tab:data} summarizes the data and controlled model set.

\begin{table}[!tbp]
\centering
\caption{Common reading sample and language-model grid.}
\label{tab:data}
\small\setlength{\tabcolsep}{3pt}
\begin{tabular}{lr}
\toprule
Quantity & Value \\
\midrule
Participants & 29 \\
Articles & 64 \\
Eligible before 3-SD & 42,558 \\
Stage-common observations & 40,769 \\
Distinct regions & 3,496 \\
Core-3 observations & 40,700 \\
Core-3 regions & 3,481 \\
Revisit proportion & 0.3744 \\
\midrule
N-gram orders & 2, 3, 4, 5, 6 \\
Training fractions & 1/16, 1/8, 1/4, 1/2, 1 \\
Seeds per partial fraction & 5 \\
Successful n-gram LMs & 105 \\
N-gram PPP fits & $105\times4=420$ \\
\bottomrule
\end{tabular}
\end{table}

\section{Experiment 1: Controlled N-gram Models}

\subsection{Training and scoring the models}

An n-gram model estimates the probability of the next token using at most the preceding $n-1$ tokens. A 2-gram uses the preceding token, while a 6-gram can use the preceding five tokens. N-grams are useful for this experiment because we can vary the history length and amount of data independently.

I reconstruct the Japanese LM training resources released by \citet{kuribayashi2021}: 411,990 original input-line/document units, 3,164,353 reconstructed sentences, and 144,111,964 SentencePiece tokens. The released data follow the MeCab, UniDic, and SentencePiece tokenization pipeline. I convert the embedded sentence-boundary marker into separate input sentences and train the models with KenLM \citep{heafield2011}. The original training script was unavailable.

The design varies three factors:
\begin{itemize}
\item \textbf{Order:} $n=2,3,4,5,6$.
\item \textbf{Training fraction:} $1/16,1/8,1/4,1/2,1$ of the released corpus.
\item \textbf{Document selection:} five samples for each partial training fraction, determined by five fixed random seeds.
\end{itemize}

The fractions are nested within each seed: a smaller sample is contained in the larger sample of that seed. For example, increasing from $1/8$ to $1/4$ retains the documents already selected and adds new ones. At full data, the five seeds lead to the same corpus, so I train one model at each order. This yields $5(4\times5+1)=105$ models; attempted 7-gram models did not train successfully.

The design provides two complementary comparisons. To study how increasing training data changes PPL and PPP, we can follow a single seed at a fixed order through five fractions. To study the effect of data selection at a given fraction, we can compare the five seeds within a single order and fraction, such as 4-gram models trained on one quarter of the corpus.

\begin{figure}[!tbp]
\centering
\small
\setlength{\tabcolsep}{3pt}
\begin{tabular}{ccccc}
\toprule
& \multicolumn{4}{c}{Training fraction}\\
Seed & $1/16$ & $1/8$ & $1/4$ & $1/2$\\
\midrule
1 & $M_{11}$ & $\rightarrow M_{12}$ & $\rightarrow M_{13}$ & $\rightarrow M_{14}$\\
2 & $M_{21}$ & $M_{22}$ & $\downarrow M_{23}$ & $M_{24}$\\
3 & $M_{31}$ & $M_{32}$ & $\downarrow M_{33}$ & $M_{34}$\\
4 & $M_{41}$ & $M_{42}$ & $\downarrow M_{43}$ & $M_{44}$\\
5 & $M_{51}$ & $M_{52}$ & $\downarrow M_{53}$ & $M_{54}$\\
\bottomrule
\end{tabular}
\caption{Training design for a fixed n-gram order. Moving across a row increases the training fraction within a fixed seed; moving down a column (illustrated at $1/4$) changes the sample at a fixed fraction. At full data all rows share one model.}
\label{fig:design}
\end{figure}

Figure~\ref{fig:design} illustrates the two comparisons. All 105 models score the same 64 stimulus articles with the same tokenizer. Surprisal is summed over the tokens in each bunsetsu. PPL is calculated on the common tokenized stimulus text. Because the tokenization is fixed, PPL can be compared directly across these models.

\begin{figure}[!tbp]
\centering
\includegraphics[width=\columnwidth]{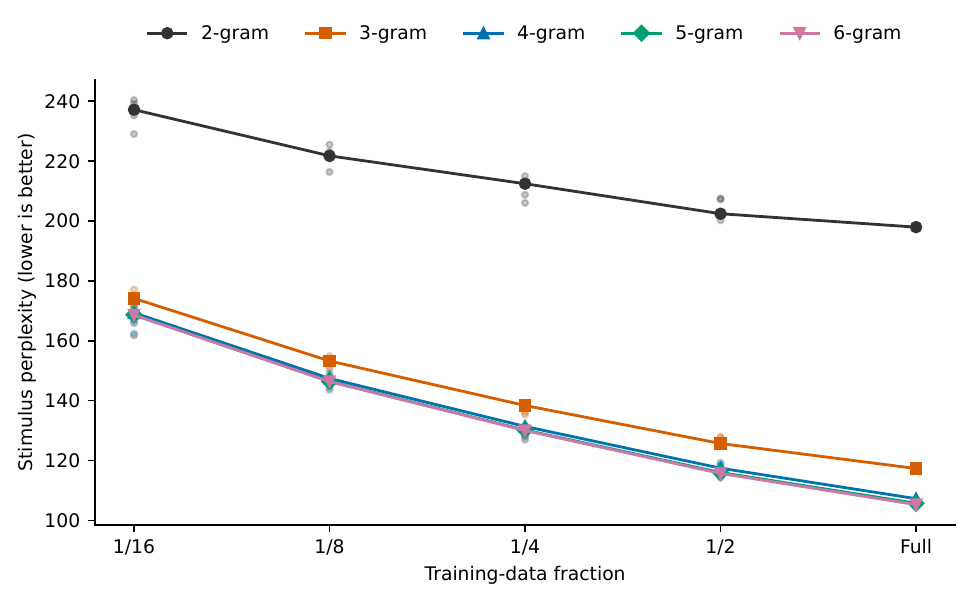}
\caption{Stimulus perplexity over the controlled 2--6-gram grid as a function of training fraction. Color, shape, and line style indicate n-gram order. Partial-training conditions contain five subsampling seeds; full-data conditions contain a single deterministic model per order.}
\label{fig:ppl}
\end{figure}

Figure~\ref{fig:ppl} illustrates the effect of training fraction on PPL. The full-data 2-, 3-, 4-, 5-, and 6-gram PPL values are 197.91, 117.32, 107.24, 105.71, and 105.25, respectively. The major improvement occurs between orders two and four; longer contexts yield smaller improvements.

\subsection{Measuring prediction of human reading}

A long bunsetsu may take longer to read simply because it contains more material. A frequent expression is generally easier to recognize than a rare one. To evaluate the additional predictive value of surprisal, I compare two statistical models with the same controls.

The baseline includes standardized current and previous bunsetsu frequency and length, their respective interactions, and three layout-position indices: screen, line, and segment. Its regression formula is
\begin{align*}
& frequency_z * length_z\\
&+ frequencyPrev_z * lengthPrev_z\\
&+ screenN_z + lineN_z + segmentN_z.
\end{align*}
Here the star includes both individual predictors and their interaction. The subscript $z$ indicates standardization (subtracting the mean and dividing by the standard deviation). Participant and article random intercepts account for differences in average reading behavior across people and articles. The three durations are modeled in log milliseconds with linear mixed-effects models, and revisit with a binomial mixed-effects model.

The full model adds standardized bunsetsu surprisal from one LM. For reading measure $s$ and LM $m$, PPP is the difference in fitted log likelihood per observation:
\begin{equation}
\mathrm{PPP}_{m,s}=
\frac{\ell(\mathrm{full}_{m,s})-\ell(\mathrm{base}_s)}{N_s}.
\label{eq:ppp}
\end{equation}
Each baseline is fitted once and reused for comparisons. A larger PPP means a larger improvement upon adding surprisal. For example, a log-likelihood increase of 40.769 across 40,769 observations gives PPP of 0.001 nats per observation. It is not a difference of 0.001 milliseconds, nor a correlation coefficient. In-sample PPP describes fit to the data; Experiment~2 evaluates prediction of unseen articles.

\subsection{Two measurements of category structure}
\label{sec:diagnostics}

To characterize what changes in the models besides average surprisal, I also calculate two measures of linguistic category structure.

\paragraph{Syntactic-category nonuniformity (SCN).} A model may assign different average surprisals to nominal, verbal and modifier phrases. I model bunsetsu surprisal in bits with position indices (\texttt{sentN}, \texttt{tokenN}) and a frequency--length interaction. The second regression adds broad syntactic category to these controls. I calculate
\[
\mathrm{SCN}_m=\frac{\ell_{\mathrm{category},m}-\ell_{\mathrm{base},m}}{N_{\mathrm{item}}}.
\]
A larger SCN indicates that knowing the syntactic category explains more variation in the LM's surprisal values beyond position, frequency, and length. SCN describes how strongly the model distinguishes categories.

\paragraph{Human--LM category-profile alignment ($A$).} Next, I ask whether the pattern of category differences is similar in human reading and the LM. I fit the human baseline with an additional category predictor for the 40,700 observations in the nominal, verbal, and modifier subset (3,481 regions). I also fit the LM surprisal regression with corresponding categories. In each case, I calculate adjusted category values and subtract their mean. Let the resulting human and LM vectors be $\mathbf h_s$ and $\mathbf l_m$. Their centered cosine similarity is
\begin{equation}
A_{m,s}=\frac{\mathbf h_s^\top\mathbf l_m}
{\lVert\mathbf h_s\rVert\lVert\mathbf l_m\rVert}.
\label{eq:alignment}
\end{equation}
For example, if human reading times and LM surprisal are both relatively high for nominal phrases and low for verbal phrases, their profiles may be positively aligned. The cosine compares the pattern regardless of the different units of the measures. Alternative category mappings, four-category profiles, bits-per-character scores and stimulus-wide support are considered as sensitivity definitions.

\subsection{Statistical comparison of the 105 models}

For text-prediction quality I use $Q=-\log(\mathrm{PPL})$, so larger values represent lower perplexity. First, I summarize the association between quality and PPP across the grid, controlling for order and the two category diagnostics:
\begin{equation}
\mathrm{PPP}_z\sim \mathrm{factor}(n)+Q_z+\mathrm{SCN}_z+A_z.
\label{eq:integrated}
\end{equation}
HC3 intervals describe uncertainty allowing for different residual variances. The models share training documents and seeds, so these intervals alone do not account for dependencies between models. A second specification includes training fraction. I also calculate Spearman rank correlations for the 25 order-by-seed trajectories across training fractions. A coefficient close to 1 means that the two measures usually increase in the same rank order.

Next, I hold both order and training fraction fixed. The 100 partial-data models form 20 groups, each containing five seeds. I subtract the group mean from predictors and PPP to examine the differences among the five samples. Full-data models are excluded because they have no seed variation.

For inference that takes the shared seeds into account, I use all $5!=120$ permutations of seed labels, applying the same permutation across all groups. In the Freedman--Lane procedure, residuals from a reduced regression are permuted, added to the fitted values, and the models are refitted. This gives a reference distribution for the incremental explained variance, $\Delta R^2$, of each predictor.

Finally, to compare slopes directly, I split standardized quality into its group mean $Q_B$ and its deviation from that mean $Q_W$. For each outcome I fit
\begin{equation}
\mathrm{PPP}_z=\alpha+\beta_B Q_B+\beta_W Q_W+\varepsilon.
\label{eq:contextual}
\end{equation}
Here $\beta_B$ describes the association between groups trained with different orders or amounts of data, and $\beta_W$ the association among samples within groups. The common-seed residual-permutation procedure evaluates the difference $\beta_W-\beta_B$. A sensitivity specification also adjusts for order and log training fraction.

\subsection{Results: The 3-, 4-, and 5-gram comparison}

The full-data 3-, 4-, and 5-grams show why we need to examine the four reading measures separately. As order increases, their PPL values fall (117.32, 107.24, and 105.71). FFT PPP increases from .000626 to .000685 and .000699. FPT PPP is highest for the 4-gram (.001984), followed by the 5-gram (.001945) and 3-gram (.001896). TOTAL PPP is highest for the 3-gram (.004135), followed by the 4-gram (.003970) and 5-gram (.003955). Revisit PPP also does not follow PPL monotonically.

\begin{figure*}[!tbp]
\centering
\includegraphics[width=.91\textwidth]{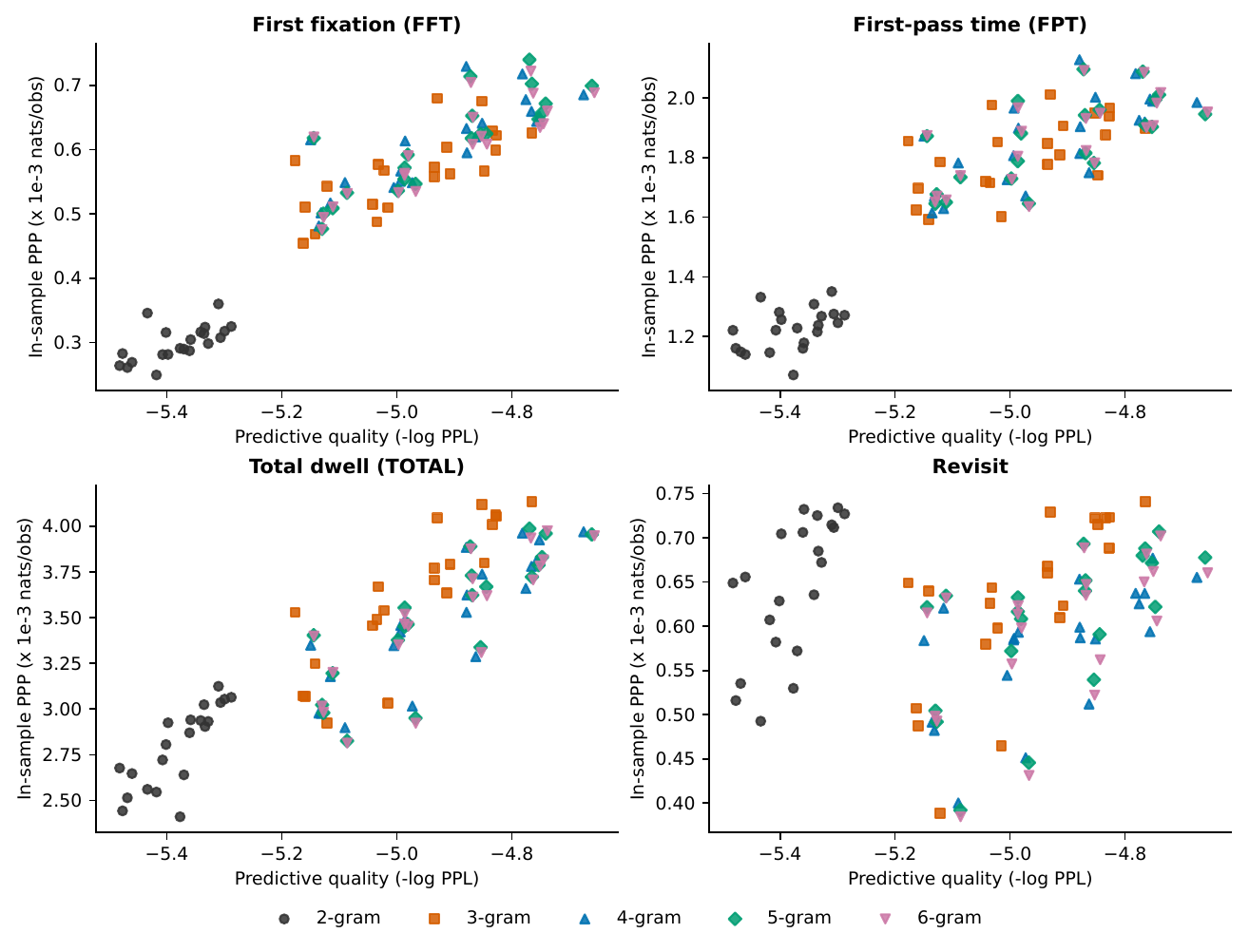}
\caption{In-sample PPP versus predictive quality across all 105 2--6-gram models. Each stage uses the same 40,769 human observations. Marker shapes and colors indicate n-gram order.}
\label{fig:stage-ppp-quality}
\end{figure*}

Figure~\ref{fig:stage-ppp-quality} extends this comparison to all 105 models. In each panel, moving right means better text prediction, while moving up means improved fit to the corresponding reading measure.

\subsection{Results: Increasing the amount of training data}

\begin{figure}[!tbp]
\centering
\includegraphics[width=\columnwidth]{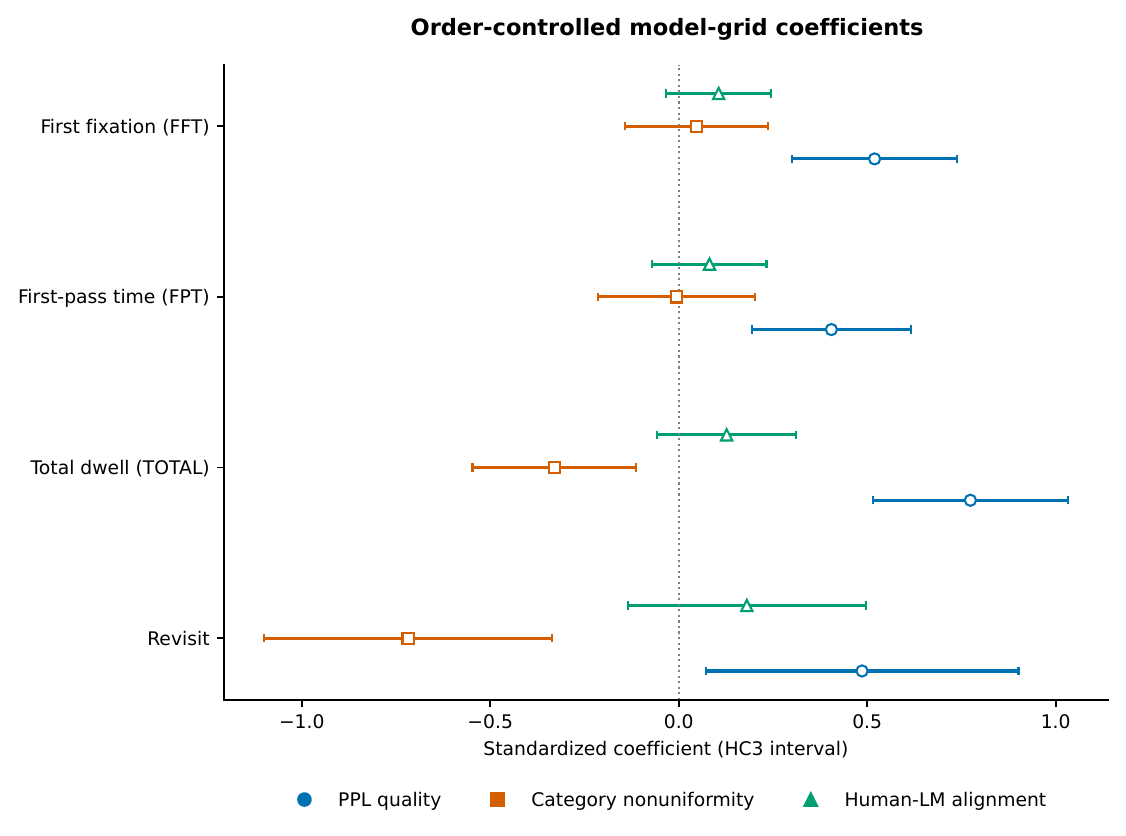}
\caption{Multivariable coefficients and HC3 intervals. Quality, category nonuniformity, and alignment are jointly adjusted for one another and n-gram order.}
\label{fig:stage-specific-coefficients}
\end{figure}

Across the 105 models, quality is positively associated with PPP after adjusting for order, SCN and alignment (Table~\ref{tab:stage-specific-coefficients}; Figure~\ref{fig:stage-specific-coefficients}). The estimates range from .405 for FPT to .774 for TOTAL. SCN is negatively associated with TOTAL and revisit, whereas the alignment estimates have intervals spanning zero.

\begin{table}[!tbp]
\centering
\caption{Standardized order-controlled model-grid coefficients with HC3 intervals (105 LMs). SCN is syntactic-category nonuniformity.}
\label{tab:stage-specific-coefficients}
\small\setlength{\tabcolsep}{3pt}
\begin{tabular}{llrrr}
\toprule
Stage & Predictor & $\beta$ & Lower & Upper \\
\midrule
FFT & Quality & 0.520 & 0.301 & 0.739 \\
 & SCN & 0.046 & -0.143 & 0.236 \\
 & Alignment & 0.106 & -0.034 & 0.246 \\
\midrule
FPT & Quality & 0.405 & 0.194 & 0.616 \\
 & SCN & -0.007 & -0.215 & 0.202 \\
 & Alignment & 0.082 & -0.070 & 0.233 \\
\midrule
TOTAL & Quality & 0.774 & 0.516 & 1.032 \\
 & SCN & -0.330 & -0.547 & -0.113 \\
 & Alignment & 0.127 & -0.057 & 0.311 \\
\midrule
Revisit & Quality & 0.486 & 0.071 & 0.901 \\
 & SCN & -0.718 & -1.099 & -0.337 \\
 & Alignment & 0.181 & -0.136 & 0.497 \\
\bottomrule
\end{tabular}
\end{table}

\begin{figure}[!tbp]
\centering
\includegraphics[width=\columnwidth]{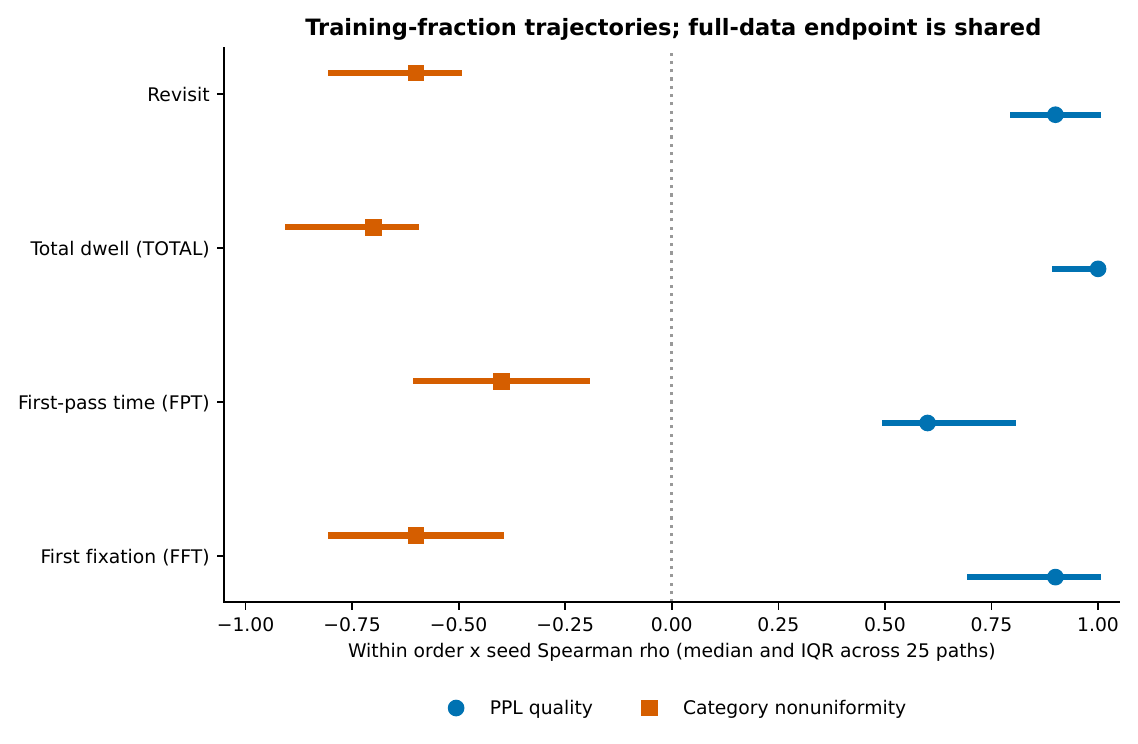}
\caption{Medians and interquartile ranges of the 25 descriptive within-order and within-seed training-fraction trajectories, computed from the model grid. The full-data endpoint is shared across seeds.}
\label{fig:traj}
\end{figure}

The positive association is especially clear when data are added to a model in a nested training sequence. Figure~\ref{fig:traj} summarizes the 25 order-by-seed trajectories. The median rank correlations between quality and PPP are .90 for FFT, .60 for FPT, 1.00 for TOTAL, and .90 for revisit. SCN tends to decrease as PPP increases (median correlations of -.60, -.40, -.70, and -.60). The trajectories share the full-data endpoint within each order; these are descriptive summaries of how the fitted models change as training data increase.

\subsection{Results: Changing the training sample at a fixed fraction}

The pattern is different when the number of training documents and model order are held fixed. Across the 20 groups of five seeds, the median within-group correlations between quality and PPP are 0.00, -.10, -.10, and -.30, respectively. The positive correlations observed as data increase are no longer apparent.

\begin{figure}[!tbp]
\centering
\includegraphics[width=\columnwidth]{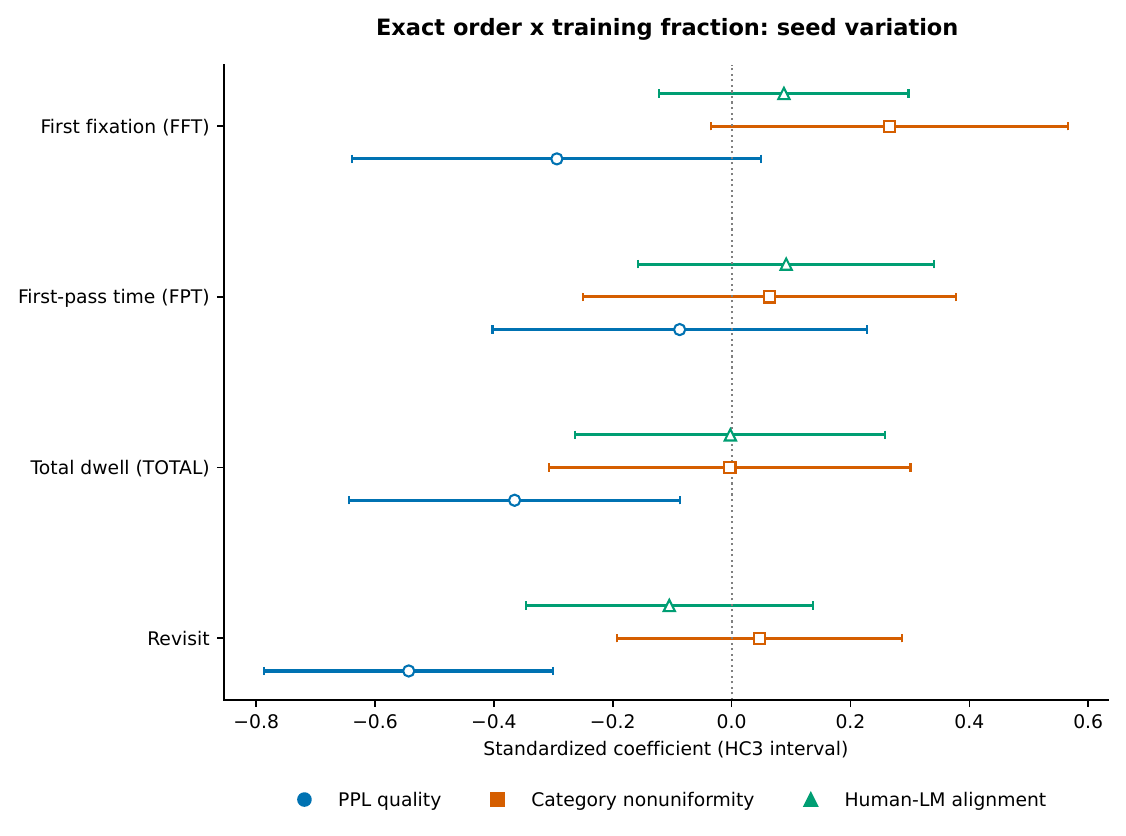}
\caption{Within-cell coefficients and HC3 intervals after exact order-by-training-fraction centering. The relevant finite-seed permutation tests appear in Table~\ref{tab:matched-condition-coefficients}.}
\label{fig:matched-condition-coefficients}
\end{figure}

Table~\ref{tab:matched-condition-coefficients} and Figure~\ref{fig:matched-condition-coefficients} show the group-centered regression estimates. The fitted quality coefficients are negative for all four outcomes. HC3 intervals exclude zero for TOTAL and revisit, but the shared-seed permutation values are .233 and .225, respectively, so the data provide limited evidence for a negative association.

\begin{table}[!tbp]
\centering
\caption{Within-cell seed contrasts: order and training fraction held fixed. $p_{\Delta R^2}$ uses the common-seed residual-permutation procedure.}
\label{tab:matched-condition-coefficients}
\small\setlength{\tabcolsep}{3pt}
\begin{tabular}{llrrrr}
\toprule
Stage & Predictor & $\beta_W$ & Lower & Upper & $p_{\Delta R^2}$ \\
\midrule
FFT & Quality & -0.294 & -0.638 & 0.050 & 0.450 \\
 & SCN & 0.265 & -0.035 & 0.565 & 0.350 \\
 & Alignment & 0.088 & -0.122 & 0.298 & 0.750 \\
\midrule
FPT & Quality & -0.087 & -0.402 & 0.227 & 0.783 \\
 & SCN & 0.063 & -0.250 & 0.377 & 0.875 \\
 & Alignment & 0.092 & -0.157 & 0.341 & 0.725 \\
\midrule
TOTAL & Quality & -0.365 & -0.643 & -0.087 & 0.233 \\
 & SCN & -0.003 & -0.307 & 0.301 & 0.983 \\
 & Alignment & -0.002 & -0.263 & 0.259 & 0.992 \\
\midrule
Revisit & Quality & -0.543 & -0.786 & -0.300 & 0.225 \\
 & SCN & 0.046 & -0.193 & 0.286 & 0.908 \\
 & Alignment & -0.105 & -0.346 & 0.137 & 0.658 \\
\bottomrule
\end{tabular}
\end{table}

\subsection{Results: Comparing the two associations directly}

\begin{figure}[!tbp]
\centering
\includegraphics[width=\columnwidth]{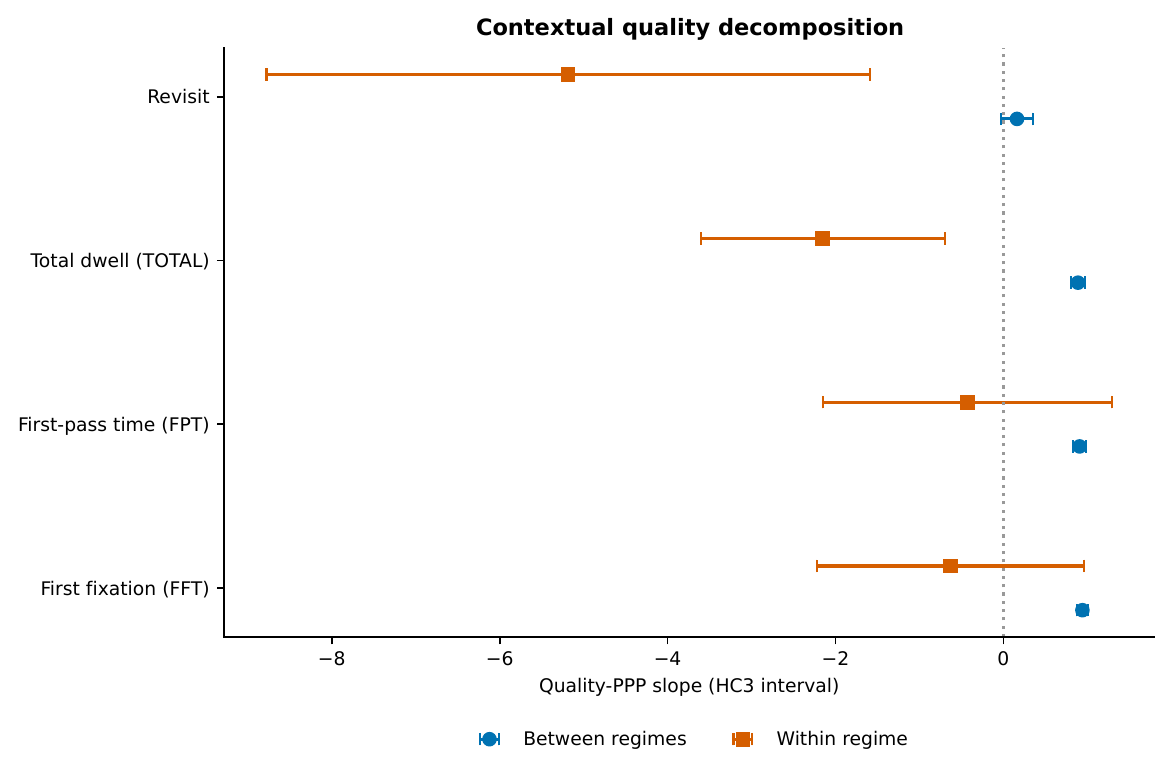}
\caption{Standardized between- and within-regime quality coefficients with HC3 intervals. The finite-seed direct contrast is assessed separately in Table~\ref{tab:contextual-quality}.}
\label{fig:contextual-quality}
\end{figure}

Table~\ref{tab:contextual-quality} and Figure~\ref{fig:contextual-quality} compare $\beta_B$ and $\beta_W$ from Equation~\ref{eq:contextual}. Between-group slopes are positive, while within-group slopes are negative. The largest estimated difference is for revisit ($-5.347$); TOTAL has a difference of $-3.041$. The smallest permutation value is .075 for TOTAL. Thus the two sets of slopes illustrate why the source of model variation matters, although the experiment does not establish a reversal. Appendix~\ref{app:shapley} reports an additional descriptive analysis of the category measures.

\begin{table}[!tbp]
\centering
\caption{Between- and within-regime standardized quality slopes. $p_{perm}$ tests their direct contrast using shared seed-label residual permutations. }
\label{tab:contextual-quality}
\small\setlength{\tabcolsep}{3pt}
\begin{tabular}{lrrrr}
\toprule
Stage & $\beta_B$ & $\beta_W$ & $\beta_W-\beta_B$ & $p_{perm}$ \\
\midrule
FFT & 0.941 & -0.631 & -1.573 & 0.117 \\
FPT & 0.908 & -0.428 & -1.336 & 0.158 \\
TOTAL & 0.889 & -2.152 & -3.041 & 0.075 \\
Revisit & 0.162 & -5.185 & -5.347 & 0.167 \\
\bottomrule
\end{tabular}
\end{table}

\section{Experiment 2: Comparing N-gram and Neural Language Models}
\label{sec:bridge}

\subsection{Models and common predictors}

N-grams give us a controlled experiment on training data. To see how their predictions compare with models used in contemporary NLP, I evaluate four Japanese-capable causal neural LMs of roughly comparable parameter scale: LLM-jp-4 8B \citep{llmjp4modelcard}, Qwen3-8B-Base \citep{qwen3report}, Llama-3.1-Swallow-8B-v0.5 \citep{swallowv05modelcard}, and LLM-jp-3 7.2B \citep{llmjp3modelcard}. Neural LMs can condition on much longer text histories than the n-grams in Experiment~1. The comparison includes five n-grams trained on the full corpus.

Each neural LM receives the ordinary written text prefix and uses its own tokenizer. I sum the token surprisals over each bunsetsu and refer to this predictor as \emph{Text Surprisal}. All four LMs have complete coverage of the 40,769 reading observations. The nine surprisal predictors are each standardized over the matched analysis items and evaluated using the same statistical baseline defined in Experiment~1. A sensitivity analysis expresses surprisal in bits per character. Since the neural models use different tokenizers, their token-level perplexities are not compared directly.

\subsection{Testing on unseen articles}

In-sample PPP measures how much an LM's surprisal helps explain the reading observations used to fit the statistical model. An important additional question is whether the estimated relationship generalizes to other text. For example, a model trained to predict the reading times of several articles about economics may fit those articles well, but will it also predict reading of a different article?

I divide the 64 articles into eight groups, called folds. For each fold, I fit the statistical models on the other seven folds and predict the human outcomes for the held-out articles. Predictor scaling is estimated only from the training items. Every article is held out once, and all models use the same folds. The score is calculated from all held-out observations:
\begin{equation}
\begin{aligned}
\mathrm{PPP}^{\mathrm{OOF}}_{m,s}
=&\frac{1}{N_s}\sum_{i=1}^{N_s}
\bigl[\log p_m(y_i\mid D_{-k(i)})\\
&-\log p_0(y_i\mid D_{-k(i)})\bigr].
\end{aligned}
\end{equation}
Here $k(i)$ is the fold containing observation $i$ and $D_{-k(i)}$ contains the other seven folds. The two predictive probabilities or densities come from the model with surprisal and the baseline without it. For durations, the score integrates over unseen article-intercept variance; for revisit, the analogous logistic-normal probability is used. Reader effects estimated from training articles are retained. The term OOF means \emph{out of fold}. A negative OOF PPP means that adding surprisal worsened held-out prediction.

To quantify uncertainty, I resample complete article score blocks, holding the fitted OOF predictions fixed. Resampling articles rather than individual observations preserves the dependence among readings of the same article. For each outcome, I directly compare the five n-grams with the four neural LMs, giving 20 paired differences. Approximate simultaneous intervals use the maximum standardized deviation across the comparison family, so they account for examining multiple pairs at once. A difference whose interval lies entirely above zero favors the n-gram; an interval spanning zero indicates an uncertain difference. These intervals quantify article-to-article variability of the fitted predictions.

\subsection{Results: In-sample comparisons}

\begin{figure*}[!tbp]
\centering
\includegraphics[width=.94\textwidth]{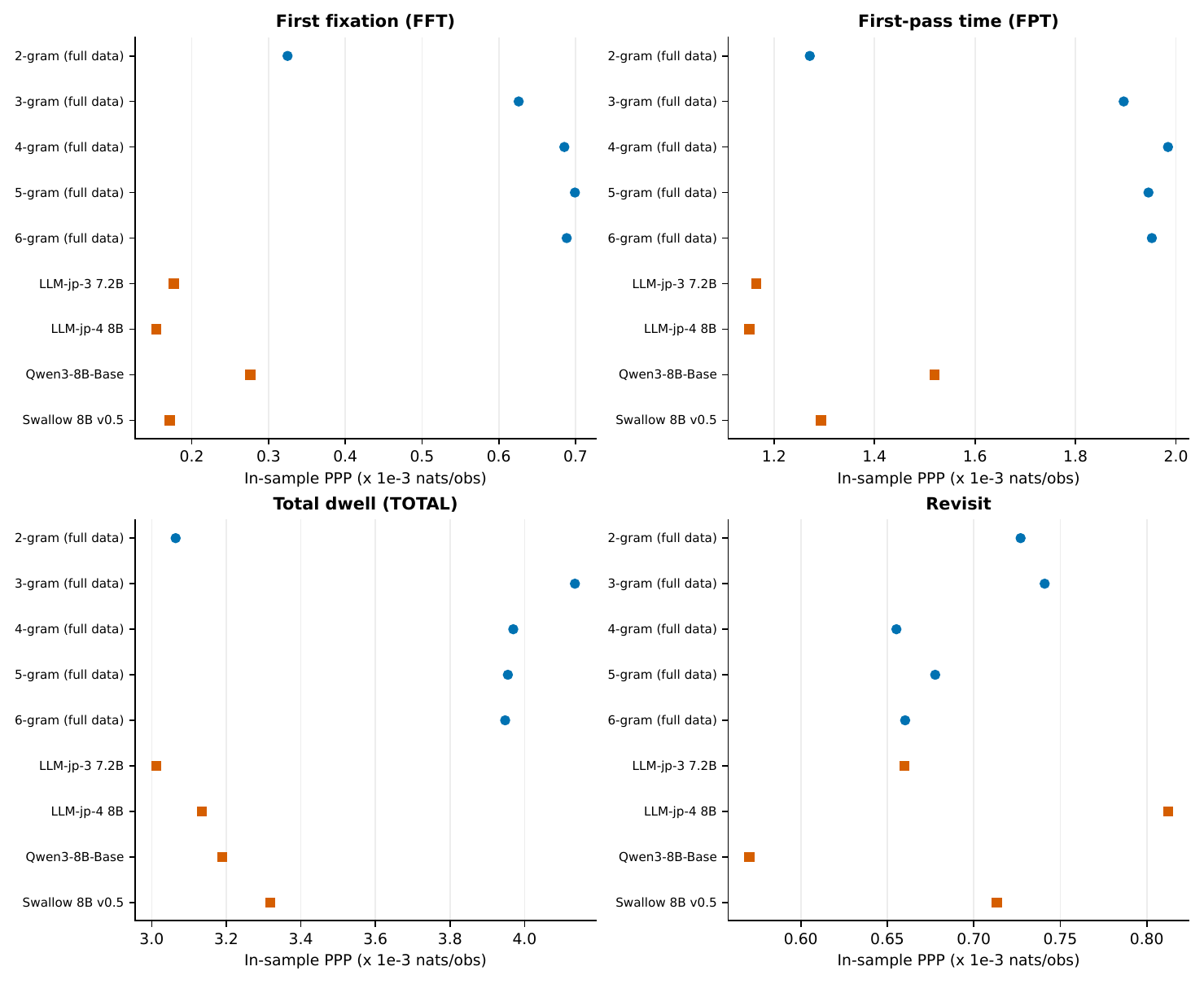}
\caption{Matched in-sample PPP for five full-data n-grams and four contemporary causal LMs. Every point uses the same 40,769 observations and baseline; all four outcomes are plotted.}
\label{fig:modern-insample}
\end{figure*}

Table~\ref{tab:modern-bridge} shows the largest in-sample PPP in each family; Figure~\ref{fig:modern-insample} shows all nine models. For FFT, FPT, and TOTAL, the largest PPP is obtained by an n-gram (5-, 4-, and 3-gram, respectively). For revisit, the largest value belongs to LLM-jp-4. The rankings are not uniform within each family: for instance, the 2-gram FPT PPP (.001271) is lower than Qwen3 (.001519). Model order and family therefore provide different rankings depending on which reading measure is examined.

\begin{table}[!tbp]
\centering
\caption{Best in-sample PPP within each model family (nats per observation).}
\label{tab:modern-bridge}
\small\setlength{\tabcolsep}{3pt}
\begin{tabular}{llrlr}
\toprule
Stage & N-gram & PPP & Neural & PPP \\
\midrule
FFT & 5-gram & 0.000699 & Qwen3 & 0.000276 \\
FPT & 4-gram & 0.001984 & Qwen3 & 0.001519 \\
TOTAL & 3-gram & 0.004135 & Swallow 8B & 0.003318 \\
Revisit & 3-gram & 0.000741 & LLM-jp-4 & 0.000812 \\
\bottomrule
\end{tabular}
\end{table}

\subsection{Results: Prediction of unseen articles}

The strongest relative n-gram advantage occurs for FFT. All 20 paired n-gram-minus-neural differences are positive, and 11 of the 20 simultaneous intervals are entirely positive. FPT has 14 positive estimates out of 20, but none of the corresponding simultaneous intervals excludes zero. For TOTAL, only five of 20 estimates favor the n-grams, with no supported difference. On revisit, all four neural LMs exceed all five n-grams in point estimates, but the simultaneous intervals span zero.

\begin{figure*}[!tbp]
\centering
\includegraphics[width=.94\textwidth]{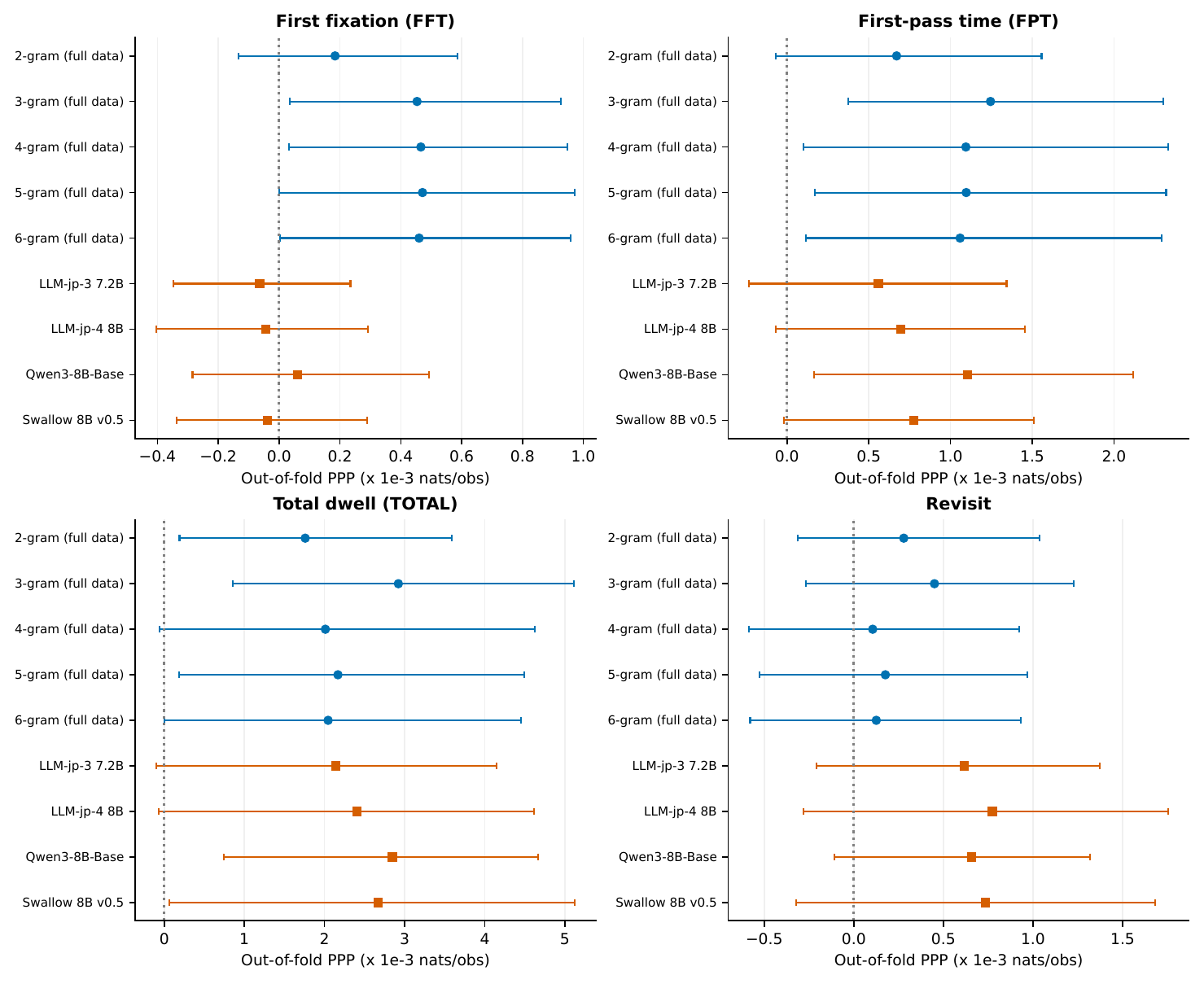}
\caption{Out-of-fold psychometric PPP on unseen articles for all nine models, with conditional article-resampling intervals. Negative values are retained and the zero-gain line is shown.}
\label{fig:article-heldout}
\end{figure*}

Table~\ref{tab:heldout-best} gives the highest held-out score in each family. Figure~\ref{fig:article-heldout} shows each model and its article-resampling interval. The best n-gram and best neural LM have positive held-out scores for FPT and TOTAL. This means that they improve prediction over their common baseline on new articles, even though the difference between the two families is uncertain. The maxima in the table are selected from the observed scores; the 20 paired comparisons give the direct family comparison.

\begin{table*}[!tbp]
\centering
\caption{Best held-out PPP by model family. Conditional article-resampling intervals hold fitted out-of-fold predictions fixed; selected winners are descriptive maxima. Units are nats per observation.}
\label{tab:heldout-best}
\small
\begin{tabular}{lllrrr}
\toprule
Stage & Family & Model & OOF PPP & Lower & Upper \\
\midrule
FFT & n-gram & 5-gram & 0.0004714 & -0.0000001 & 0.0009725 \\
 & contemporary LM & Qwen3 & 0.0000601 & -0.0002848 & 0.0004933 \\
\midrule
FPT & n-gram & 3-gram & 0.0012447 & 0.0003738 & 0.0023006 \\
 & contemporary LM & Qwen3 & 0.0011028 & 0.0001675 & 0.0021165 \\
\midrule
TOTAL & n-gram & 3-gram & 0.0029214 & 0.0008510 & 0.0051081 \\
 & contemporary LM & Qwen3 & 0.0028460 & 0.0007399 & 0.0046669 \\
\midrule
Revisit & n-gram & 3-gram & 0.0004500 & -0.0002688 & 0.0012269 \\
 & contemporary LM & LLM-jp-4 & 0.0007726 & -0.0002798 & 0.0017534 \\
\bottomrule
\end{tabular}
\end{table*}

The main estimates weight observations equally. Giving each article equal weight changes the size and sometimes the direction of gains, particularly for the later reading measures. In contrast with a single ranking of nine models, the results reveal where the local context captured by n-grams is most useful: the first fixation.

\section{Experiment 3: Using Reader-Specific Context}

\subsection{Text Surprisal and ScanPath Surprisal}

Until now, the LM has received every region before the target in written order. But consider a sentence composed of bunsetsu $A,B,C,D$. One reader may visit $A,B,C$ before reaching $D$. Another may skip $B$ and visit only $A,C$. Both readers receive the same Text Surprisal for $D$, because the model conditions on $A,B,C$. A model using the history of the actual reader would instead compute two probabilities:
\[
P_m(D\mid A,B,C)\quad\text{and}\quad P_m(D\mid A,C).
\]

I call the surprisal computed from the actual sequence of encountered regions \emph{ScanPath Surprisal}. It is calculated with the same four neural LMs used in Experiment~2. For each reader and trial, I list the text of the bunsetsu in the order of their first encounters, removing repeated visits from the history. For any target, I take the history immediately before its first visit. For example, a path $A,C,A,B,D$ provides context $A,C,B$ for $D$. This context may differ in both membership and ordering from the written prefix.

The predictor is fixed at the target's first encounter for all four reading measures. The same value is used for FFT, FPT, TOTAL, and revisit, so information from later visits to the target is not included. These first-exposure predictors join uniquely to the common 40,769 observations.

\subsection{Does reader history add information beyond written text?}

For each neural LM and reading measure, I compare a regression containing Text Surprisal with a regression containing both Text Surprisal and ScanPath Surprisal. All other predictors remain the same. The article folds are those used in Experiment~2. The incremental held-out score is
\begin{equation}
\begin{aligned}
\Delta^{\mathrm{OOF}}_{\mathrm{scan}}
=&\frac{1}{N_s}\sum_{i=1}^{N_s}
\bigl[\log p_{\mathrm{Text+Scan}}(y_i)\\
&-\log p_{\mathrm{Text}}(y_i)\bigr].
\end{aligned}
\end{equation}
Both predictive models are fitted without the article containing $i$. A positive gain means that observed reader history improves prediction beyond ordinary Text Surprisal on new articles. In this experiment, the simultaneous intervals cover all 16 comparisons (four LMs by four outcomes). The history is an observed reader-specific input, so this analysis evaluates conditional prediction given that history.

\subsection{Results}

\begin{figure*}[!tbp]
\centering
\includegraphics[width=.94\textwidth]{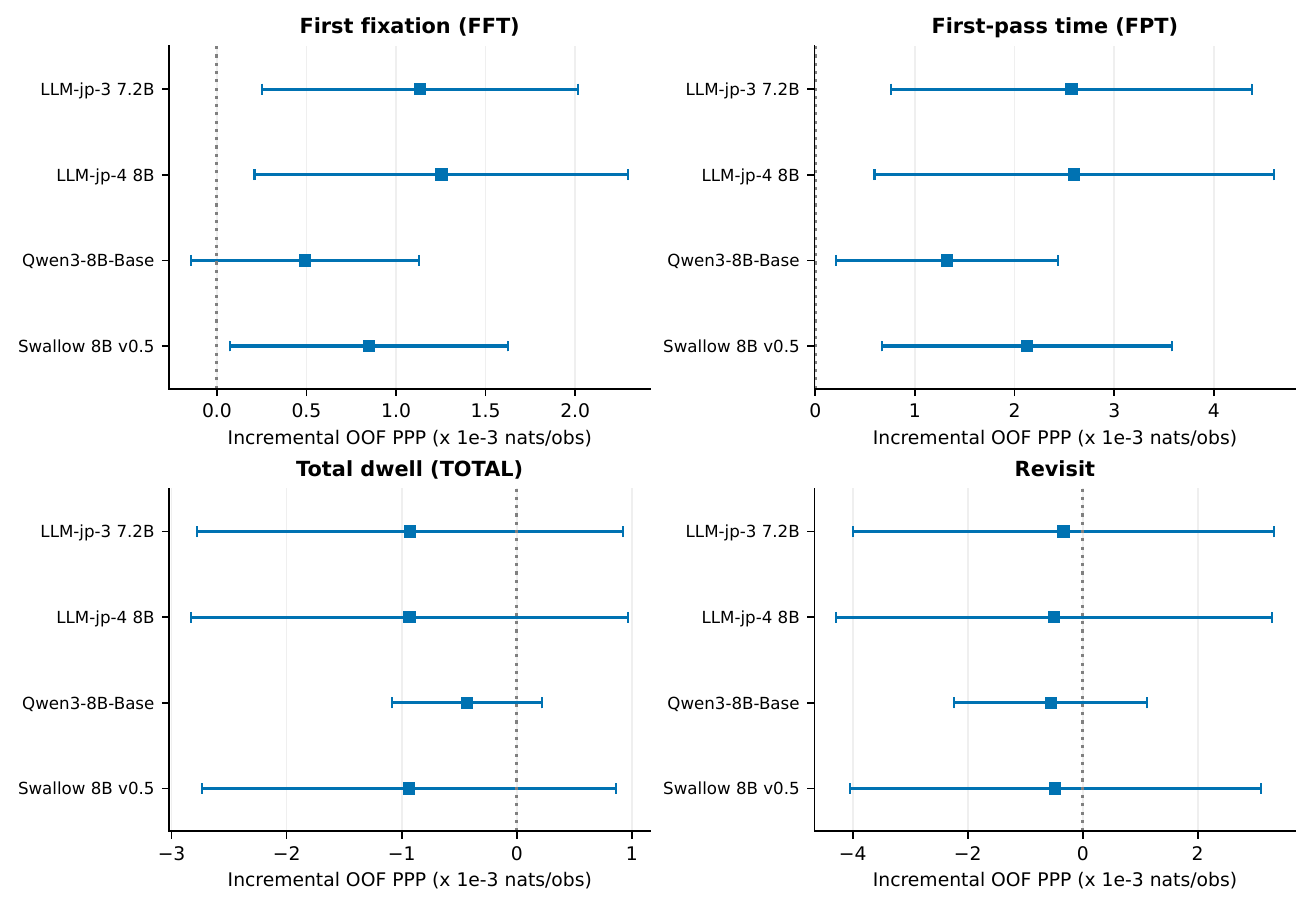}
\caption{Incremental first-exposure ScanPath gains over matched Text-only prediction. Intervals are approximate simultaneous conditional article-resampling intervals (16 comparisons).}
\label{fig:scanpath-heldout}
\end{figure*}

Figure~\ref{fig:scanpath-heldout} shows the incremental OOF gain for each model and measure; Table~\ref{tab:scanpath-heldout} summarizes the range. For FFT, the gain ranges from .000492 to .001253 nats per observation, with three of four simultaneous intervals entirely positive. For FPT, all four LMs obtain positive gains (.001322 to .002597), and all four simultaneous intervals lie above zero. Thus the encountered history consistently supplies useful additional information for first-pass prediction.

For TOTAL and revisit, the point estimates are negative for all four LMs and the simultaneous intervals span zero. The data do not show improved later-stage prediction from a history fixed at first exposure. With equal article weights, the TOTAL effects are also negative, but the pointwise Qwen3 interval nearly touches zero. A bits-per-character representation retains the positive simultaneous FPT gains for all four LMs and the lack of supported gains for TOTAL and revisit.

\begin{table}[!tbp]
\centering
\caption{Incremental article-held-out PPP from adding first-exposure ScanPath Surprisal to Text Surprisal (nats per observation). Intervals are approximate simultaneous intervals over four LMs and four outcomes.}
\label{tab:scanpath-heldout}
\small\setlength{\tabcolsep}{3pt}
\begin{tabular}{lrrl}
\toprule
Stage & Min. & Max. & Support \\
\midrule
FFT & 0.000492 & 0.001253 & 3/4 LMs \\
FPT & 0.001322 & 0.002597 & 4/4 LMs \\
TOTAL & -0.000936 & -0.000432 & none \\
Revisit & -0.000556 & -0.000338 & none \\
\bottomrule
\end{tabular}
\end{table}

\section{Discussion}

\subsection{Training amount versus training sample}

The 105-model experiment provides two ways of examining the quality--power relationship. As training data increase in nested sequences, perplexity typically decreases and PPP increases. The median correlations for TOTAL and revisit are particularly high. However, changing the training-document sample while keeping the fraction and model order fixed gives weak or negative correlations. The direct between--within permutation tests do not establish a difference at the .05 level.

This contrast suggests examining the training conditions behind a perplexity value. Increasing the amount of data may improve estimates of many contextual probabilities at once. Two models trained on the same amount of data may instead differ in which words, constructions, or topics are well represented in their samples. Perplexity averages over the text and cannot show which differences make a model useful in predicting reading. Larger sets of independently sampled training corpora would help determine whether these observations generalize.

\subsection{Reading is not a single process}

The second experiment finds the clearest relative advantage of n-grams for first fixation on unseen articles. A plausible interpretation is that local textual expectations are particularly useful for the initial response to a bunsetsu. Later measures aggregate more processing, potentially involving integration across phrases, reanalysis, and rereading. The larger neural models might offer useful information about these later behaviors, but the paired held-out comparisons for FPT, TOTAL, and revisit do not resolve a family advantage.

The category analyses are relevant to this question. Across the grid, SCN has negative order-adjusted associations with TOTAL and revisit, beyond the average quality and category alignment measures. Human--LM category alignment, based on three adjusted category values, has uncertain estimates. More detailed category analyses could identify where two models with similar PPL differ in their word and phrase expectations.

\subsection{Reader history and the first pass}

The third experiment shows that adding a predictor based on previously encountered regions improves first-pass prediction for all four neural models. This provides a reason to distinguish written context from encountered context when modeling reading. The history recorded before the first visit is especially relevant to FPT. Later rereading may depend on information acquired after that first visit. Investigating fixation-level updates to the reader's history, as in \citet{mooneyho2026}, is a natural extension for predicting these later stages.

\section{Limitations}

The controlled experiment uses five document samples per partial-data fraction and an n-gram reconstruction. The shared-label residual-permutation procedure has limited resolution with five seeds and estimates nuisance parameters. The category diagnostics are sensitive to category definitions and the low-dimensional alignment profile. The mixed-effects models include random intercepts but do not establish robustness to alternative random-slope specifications.

The neural LMs differ in training data, tokenization, architecture, and potential exposure to related newspaper texts during pretraining. This exposure has not been audited. Their differences in PPP cannot isolate the effect of architecture or training amount. The held-out tests concern new articles read by participants represented in training; generalization to new readers and other genres remains to be tested. The article-resampling intervals condition on the fitted predictions rather than refitting the models in each resample.

ScanPath Surprisal uses observed gaze history, and the history can contain material in noncanonical order. The four causal LMs use an autoregressive factorization of that order. The representation is a first-exposure history without a model of forgetting, unlike the richer accessibility model of \citet{mooneyho2026}.

\section{Ethics and Data Statement}

The eye-tracking experiment was conducted under ethics approval at the National Institute for Japanese Language and Linguistics and Tokyo Metropolitan University. The analyses use de-identified behavioral measures. The stimulus texts derive from the Nikkei Newspaper Article Open Corpus. The analysis code records model-grid provenance, training fractions, subsampling seeds, and hashes of major inputs. The eye-tracking annotations and associated derived data are planned to be released through the distribution site of the corpus. The underlying newspaper text remains subject to its licensing and access conditions.

\section{Conclusion}

I investigated the relationship between language-model perplexity and human reading prediction through three experiments on Japanese newspaper reading. In the 105-model n-gram grid, increasing the amount of training data generally improved both text prediction and psychometric predictive power, while the association among different samples at fixed data fractions was weak. In a comparison of five n-grams with four neural LMs, n-grams had the clearest relative advantage in predicting first-fixation time on unseen articles. Adding reader-specific first-exposure ScanPath Surprisal consistently improved first-pass prediction for the neural LMs.

Better prediction of text and better prediction of human reading are related goals, but the relationship depends on the way the model learns, the reading measure, and the information available to the model. These three aspects provide concrete targets for studying and improving computational models of reading.

\makeatletter
\ifacl@anonymize\else
\section*{Acknowledgments}
I thank the participants who contributed the eye-tracking data and the colleagues involved in constructing and maintaining the underlying Japanese language resources. This work was supported by the Advanced Language Science (E3P) Research Center project at the National Institute for Japanese Language and Linguistics (NINJAL).
\fi
\makeatother

\bibliography{humanlike_reading_stage}

@inproceedings{hale2001,
  title = {A Probabilistic {E}arley Parser as a Psycholinguistic Model},
  author = {Hale, John},
  booktitle = {Second Meeting of the North American Chapter of the Association for Computational Linguistics},
  year = {2001},
  url = {https://aclanthology.org/N01-1021/}
}

@article{levy2008,
  title = {Expectation-Based Syntactic Comprehension},
  author = {Levy, Roger},
  journal = {Cognition},
  volume = {106},
  number = {3},
  pages = {1126--1177},
  year = {2008},
  doi = {10.1016/j.cognition.2007.05.006}
}

@article{smithlevy2013,
  title = {The Effect of Word Predictability on Reading Time Is Logarithmic},
  author = {Smith, Nathaniel J. and Levy, Roger},
  journal = {Cognition},
  volume = {128},
  number = {3},
  pages = {302--319},
  year = {2013},
  doi = {10.1016/j.cognition.2013.02.013}
}

@article{rayner1998,
  title = {Eye Movements in Reading and Information Processing: 20 Years of Research},
  author = {Rayner, Keith},
  journal = {Psychological Bulletin},
  volume = {124},
  number = {3},
  pages = {372--422},
  year = {1998},
  doi = {10.1037/0033-2909.124.3.372}
}

@inproceedings{goodkind2018,
  title = {Predictive Power of Word Surprisal for Reading Times Is a Linear Function of Language Model Quality},
  author = {Goodkind, Adam and Bicknell, Klinton},
  booktitle = {Proceedings of the 8th Workshop on Cognitive Modeling and Computational Linguistics},
  pages = {10--18},
  year = {2018},
  address = {Salt Lake City, Utah},
  publisher = {Association for Computational Linguistics},
  doi = {10.18653/v1/W18-0102},
  url = {https://aclanthology.org/W18-0102/}
}

@inproceedings{asahara2016,
  title = {Reading-Time Annotations for ``{B}alanced {C}orpus of {C}ontemporary {W}ritten {J}apanese''},
  author = {Asahara, Masayuki and Ono, Hajime and Miyamoto, Edson T.},
  booktitle = {Proceedings of COLING 2016, the 26th International Conference on Computational Linguistics: Technical Papers},
  pages = {684--694},
  year = {2016},
  address = {Osaka, Japan},
  publisher = {The COLING 2016 Organizing Committee},
  url = {https://aclanthology.org/C16-1066/}
}

@article{asahara2019bccwjeyetrack,
  author = {Asahara, Masayuki and Ono, Hajime and Miyamoto, Edson T.},
  title = {{BCCWJ-EyeTrack}: ``Gendai Nihongo Kakikotoba Kink{\=o} K{\=o}pasu'' ni taisuru yomi-jikan fuyo to sono bunseki [{Reading-Time Annotation and Analysis for the Balanced Corpus of Contemporary Written Japanese}]},
  journal = {{Gengo Kenkyu}},
  volume = {156},
  pages = {67--96},
  year = {2019},
  doi = {10.11435/gengo.156.0_67},
  note = {In Japanese}
}

@inproceedings{futrell2018,
  title = {The Natural Stories Corpus},
  author = {Futrell, Richard and Gibson, Edward and Tily, Harry J. and Blank, Idan and Vishnevetsky, Anastasia and Piantadosi, Steven and Fedorenko, Evelina},
  booktitle = {Proceedings of the Eleventh International Conference on Language Resources and Evaluation},
  year = {2018},
  address = {Miyazaki, Japan},
  publisher = {European Language Resources Association},
  url = {https://aclanthology.org/L18-1012/}
}

@inproceedings{kuribayashi2021,
  title = {Lower Perplexity Is Not Always Human-Like},
  author = {Kuribayashi, Tatsuki and Oseki, Yohei and Ito, Takumi and Yoshida, Ryo and Asahara, Masayuki and Inui, Kentaro},
  booktitle = {Proceedings of the 59th Annual Meeting of the Association for Computational Linguistics and the 11th International Joint Conference on Natural Language Processing (Volume 1: Long Papers)},
  pages = {5203--5217},
  year = {2021},
  address = {Online},
  publisher = {Association for Computational Linguistics},
  doi = {10.18653/v1/2021.acl-long.405},
  url = {https://aclanthology.org/2021.acl-long.405/}
}

@inproceedings{meister2021,
  title = {Revisiting the Uniform Information Density Hypothesis},
  author = {Meister, Clara and Pimentel, Tiago and Haller, Patrick and J{\"a}ger, Lena and Cotterell, Ryan and Levy, Roger},
  booktitle = {Proceedings of the 2021 Conference on Empirical Methods in Natural Language Processing},
  pages = {963--980},
  year = {2021},
  address = {Online and Punta Cana, Dominican Republic},
  publisher = {Association for Computational Linguistics},
  doi = {10.18653/v1/2021.emnlp-main.74},
  url = {https://aclanthology.org/2021.emnlp-main.74/}
}

@inproceedings{merkxfrank2021,
  title = {Human Sentence Processing: Recurrence or Attention?},
  author = {Merkx, Danny and Frank, Stefan L.},
  booktitle = {Proceedings of the Workshop on Cognitive Modeling and Computational Linguistics},
  pages = {12--22},
  year = {2021},
  address = {Online},
  publisher = {Association for Computational Linguistics},
  doi = {10.18653/v1/2021.cmcl-1.2},
  url = {https://aclanthology.org/2021.cmcl-1.2/}
}

@inproceedings{devarda2023,
  title = {Scaling in Cognitive Modelling: A Multilingual Approach to Human Reading Times},
  author = {de Varda, Andrea and Marelli, Marco},
  booktitle = {Proceedings of the 61st Annual Meeting of the Association for Computational Linguistics (Volume 2: Short Papers)},
  pages = {139--149},
  year = {2023},
  address = {Toronto, Canada},
  publisher = {Association for Computational Linguistics},
  doi = {10.18653/v1/2023.acl-short.14},
  url = {https://aclanthology.org/2023.acl-short.14/}
}

@article{ohschuler2023tacl,
  title = {Why Does Surprisal From Larger Transformer-Based Language Models Provide a Poorer Fit to Human Reading Times?},
  author = {Oh, Byung-Doh and Schuler, William},
  journal = {Transactions of the Association for Computational Linguistics},
  volume = {11},
  pages = {336--350},
  year = {2023},
  publisher = {MIT Press},
  doi = {10.1162/tacl_a_00548},
  url = {https://aclanthology.org/2023.tacl-1.20/}
}

@inproceedings{ohschuler2023tokens,
  title = {Transformer-Based Language Model Surprisal Predicts Human Reading Times Best with About Two Billion Training Tokens},
  author = {Oh, Byung-Doh and Schuler, William},
  booktitle = {Findings of the Association for Computational Linguistics: EMNLP 2023},
  pages = {1915--1921},
  year = {2023},
  address = {Singapore},
  publisher = {Association for Computational Linguistics},
  doi = {10.18653/v1/2023.findings-emnlp.128},
  url = {https://aclanthology.org/2023.findings-emnlp.128/}
}

@inproceedings{wilcox2023quality,
  title = {Language Model Quality Correlates with Psychometric Predictive Power in Multiple Languages},
  author = {Wilcox, Ethan and Meister, Clara and Cotterell, Ryan and Pimentel, Tiago},
  booktitle = {Proceedings of the 2023 Conference on Empirical Methods in Natural Language Processing},
  pages = {7503--7511},
  year = {2023},
  address = {Singapore},
  publisher = {Association for Computational Linguistics},
  doi = {10.18653/v1/2023.emnlp-main.466},
  url = {https://aclanthology.org/2023.emnlp-main.466/}
}

@article{wilcox2023testing,
  title = {Testing the Predictions of Surprisal Theory in 11 Languages},
  author = {Wilcox, Ethan G. and Pimentel, Tiago and Meister, Clara and Cotterell, Ryan and Levy, Roger P.},
  journal = {Transactions of the Association for Computational Linguistics},
  volume = {11},
  pages = {1451--1470},
  year = {2023},
  publisher = {MIT Press},
  doi = {10.1162/tacl_a_00612},
  url = {https://aclanthology.org/2023.tacl-1.82/}
}

@inproceedings{kuribayashi2024,
  title = {Psychometric Predictive Power of Large Language Models},
  author = {Kuribayashi, Tatsuki and Oseki, Yohei and Baldwin, Timothy},
  booktitle = {Findings of the Association for Computational Linguistics: NAACL 2024},
  pages = {1983--2005},
  year = {2024},
  address = {Mexico City, Mexico},
  publisher = {Association for Computational Linguistics},
  doi = {10.18653/v1/2024.findings-naacl.129},
  url = {https://aclanthology.org/2024.findings-naacl.129/}
}

@inproceedings{kiegeland2024,
  title = {Reverse-Engineering the Reader},
  author = {Kiegeland, Samuel and Wilcox, Ethan and Amini, Afra and Reich, David Robert and Cotterell, Ryan},
  booktitle = {Proceedings of the 2024 Conference on Empirical Methods in Natural Language Processing},
  pages = {9367--9389},
  year = {2024},
  address = {Miami, Florida, USA},
  publisher = {Association for Computational Linguistics},
  doi = {10.18653/v1/2024.emnlp-main.526},
  url = {https://aclanthology.org/2024.emnlp-main.526/}
}

@inproceedings{liu2024temperature,
  title = {Temperature-Scaling Surprisal Estimates Improve Fit to Human Reading Times -- but Does It Do So for the ``Right Reasons''?},
  author = {Liu, Tong and {\v{S}}krjanec, Iza and Demberg, Vera},
  booktitle = {Proceedings of the 62nd Annual Meeting of the Association for Computational Linguistics (Volume 1: Long Papers)},
  pages = {9598--9619},
  year = {2024},
  address = {Bangkok, Thailand},
  publisher = {Association for Computational Linguistics},
  doi = {10.18653/v1/2024.acl-long.519},
  url = {https://aclanthology.org/2024.acl-long.519/}
}

@inproceedings{oh2024frequency,
  title = {Frequency Explains the Inverse Correlation of Large Language Models' Size, Training Data Amount, and Surprisal's Fit to Reading Times},
  author = {Oh, Byung-Doh and Yue, Shisen and Schuler, William},
  booktitle = {Proceedings of the 18th Conference of the European Chapter of the Association for Computational Linguistics (Volume 1: Long Papers)},
  pages = {2644--2663},
  year = {2024},
  address = {St. Julian's, Malta},
  publisher = {Association for Computational Linguistics},
  doi = {10.18653/v1/2024.eacl-long.162},
  url = {https://aclanthology.org/2024.eacl-long.162/}
}

@inproceedings{aoyama2025,
  title = {Language Models Grow Less Humanlike beyond Phase Transition},
  author = {Aoyama, Tatsuya and Wilcox, Ethan},
  booktitle = {Proceedings of the 63rd Annual Meeting of the Association for Computational Linguistics (Volume 1: Long Papers)},
  pages = {24938--24958},
  year = {2025},
  address = {Vienna, Austria},
  publisher = {Association for Computational Linguistics},
  doi = {10.18653/v1/2025.acl-long.1214},
  url = {https://aclanthology.org/2025.acl-long.1214/}
}

@article{kuribayashi2025,
  title = {Large Language Models Are Human-Like Internally},
  author = {Kuribayashi, Tatsuki and Oseki, Yohei and Taieb, Souhaib Ben and Inui, Kentaro and Baldwin, Timothy},
  journal = {Transactions of the Association for Computational Linguistics},
  volume = {13},
  pages = {1743--1766},
  year = {2025},
  publisher = {MIT Press},
  doi = {10.1162/tacl.a.58},
  url = {https://aclanthology.org/2025.tacl-1.78/}
}

@inproceedings{yoshida2025,
  title = {Investigating Psychometric Predictive Power of Syntactic Attention},
  author = {Yoshida, Ryo and Sugimoto, Yushi and Oseki, Yohei},
  booktitle = {Proceedings of the 29th Conference on Computational Natural Language Learning},
  pages = {407--418},
  year = {2025},
  address = {Vienna, Austria},
  publisher = {Association for Computational Linguistics},
  doi = {10.18653/v1/2025.conll-1.27},
  url = {https://aclanthology.org/2025.conll-1.27/}
}

@inproceedings{oh2025granularity,
  title = {The Impact of Token Granularity on the Predictive Power of Language Model Surprisal},
  author = {Oh, Byung-Doh and Schuler, William},
  booktitle = {Proceedings of the 63rd Annual Meeting of the Association for Computational Linguistics (Volume 1: Long Papers)},
  pages = {4150--4162},
  year = {2025},
  address = {Vienna, Austria},
  publisher = {Association for Computational Linguistics},
  doi = {10.18653/v1/2025.acl-long.209},
  url = {https://aclanthology.org/2025.acl-long.209/}
}

@inproceedings{oh2025leakage,
  title = {The Inverse Scaling Effect of Pre-Trained Language Model Surprisal Is Not Due to Data Leakage},
  author = {Oh, Byung-Doh and Zhu, Hongao and Schuler, William},
  booktitle = {Findings of the Association for Computational Linguistics: ACL 2025},
  pages = {1820--1827},
  year = {2025},
  address = {Vienna, Austria},
  publisher = {Association for Computational Linguistics},
  doi = {10.18653/v1/2025.findings-acl.91},
  url = {https://aclanthology.org/2025.findings-acl.91/}
}

@inproceedings{wang2025structure,
  title = {Extracting Structure from an {LLM} -- How to Improve on Surprisal-Based Models of Human Language Processing},
  author = {Wang, Daphne and Sadrzadeh, Mehrnoosh and Stanojevi{\'c}, Milo{\v{s}} and Chow, Wing-Yee and Breheny, Richard},
  booktitle = {Proceedings of the 31st International Conference on Computational Linguistics},
  pages = {4938--4944},
  year = {2025},
  address = {Abu Dhabi, UAE},
  publisher = {Association for Computational Linguistics},
  url = {https://aclanthology.org/2025.coling-main.329/}
}

@inproceedings{tsipidi2026,
  title = {Probing for Reading Times},
  author = {Tsipidi, Eleftheria and Kiegeland, Samuel and Re, Francesco Ignazio and Xu, Tianyang and Giulianelli, Mario and Stanczak, Karolina and Cotterell, Ryan},
  booktitle = {Proceedings of the 64th Annual Meeting of the Association for Computational Linguistics (Volume 1: Long Papers)},
  pages = {12618--12642},
  year = {2026},
  address = {San Diego, California, United States},
  publisher = {Association for Computational Linguistics},
  doi = {10.18653/v1/2026.acl-long.575},
  url = {https://aclanthology.org/2026.acl-long.575/}
}

@misc{NikkeiOpenCorpus,
  author = {{Nihon Keizai Shimbunsha}},
  title = {{Nihon Keizai Shimbun Kiji Open Corpus} [{Nikkei Newspaper Article Open Corpus}]},
  year = {2023},
  howpublished = {Nikkei Inc.},
  note = {In Japanese. Corpus resource released on 13 March 2023; developed with the National Institute for Japanese Language and Linguistics from approximately 100 articles selected from the January--February 2013 morning and evening editions. Accessed 30 September 2026},
  url = {https://nkbb.nikkei.co.jp/article/corpus/}
}

@article{qwen3report,
  author = {Yang, An and Li, Anfeng and Yang, Baosong and Zhang, Beichen and Hui, Binyuan and Zheng, Bo and Yu, Bowen and Gao, Chang and Huang, Chengen and Lv, Chenxu and others},
  title = {Qwen3 Technical Report},
  journal = {arXiv preprint arXiv:2505.09388},
  year = {2025},
  url = {https://arxiv.org/abs/2505.09388}
}

@misc{llmjp4modelcard,
  author = {{LLM-jp}},
  title = {llm-jp-4-8b-base: Model Card},
  year = {2026},
  howpublished = {Hugging Face},
  url = {https://huggingface.co/llm-jp/llm-jp-4-8b-base},
  note = {Accessed 2 October 2026}
}

@misc{llmjp3modelcard,
  author = {{LLM-jp}},
  title = {llm-jp-3-7.2b: Model Card},
  year = {2026},
  howpublished = {Hugging Face},
  url = {https://huggingface.co/llm-jp/llm-jp-3-7.2b},
  note = {Accessed 2 October 2026}
}

@misc{swallowv05modelcard,
  author = {{Swallow Team}},
  title = {Llama-3.1-Swallow-8B-v0.5: Model Card},
  year = {2025},
  howpublished = {Hugging Face},
  url = {https://huggingface.co/tokyotech-llm/Llama-3.1-Swallow-8B-v0.5},
  note = {Released 25 June 2025; accessed 2 October 2026}
}

@inproceedings{mooneyho2026,
  author = {Michael Mooney and Edmond S. L. Ho},
  title = {Towards A Scanpath-Conditioned Surprisal Theory: Modeling Reader Information States},
  booktitle = {Proceedings of the 64th Annual Meeting of the Association for Computational Linguistics (Volume 1: Long Papers)},
  pages = {41366--41380},
  address = {San Diego, California, United States},
  publisher = {Association for Computational Linguistics},
  year = {2026},
  doi = {10.18653/v1/2026.acl-long.1919},
  url = {https://aclanthology.org/2026.acl-long.1919/}
}

@inproceedings{heafield2011,
  author = {Heafield, Kenneth},
  title = {{KenLM}: Faster and Smaller Language Model Queries},
  booktitle = {Proceedings of the Sixth Workshop on Statistical Machine Translation},
  year = {2011},
  pages = {187--197},
  address = {Edinburgh, Scotland},
  publisher = {Association for Computational Linguistics},
  url = {https://aclanthology.org/W11-2123/}
}
\clearpage
\appendix
\section{Sample Provenance and Exclusion Audit}
\label{app:sample-audit}

The analysis reconstructs the same pre-three-SD sample using the old and corrected SUW-frequency inputs. The text and eye-tracking records, the lexical item keys, and the language-model surprisal scores are held fixed. The corrected values are looked up by \texttt{bunsetsu\_uid}; previous-bunsetsu frequency is determined by the original within-line sequence. The complete-case rule requires finite values for both frequencies, frequency-interacting length terms, position controls, and the three original n-gram anchors. Punctuation/numeral, original-line-boundary, and positive-outcome criteria are then applied unchanged. The three continuous outcomes are restricted sequentially to within three standard deviations of their means in the same pre-outlier stage-0 population.

\begin{table}[!tbp]
\centering
\caption{Independently reconstructed old/corrected observation counts under the same code and outcome data.}
\label{tab:correction-audit}
\small\setlength{\tabcolsep}{3pt}
\begin{tabular}{lrrr}
\toprule
Sampling stage & Old & Corrected & Change \\
\midrule
Original RT rows & 102,826 & 102,826 & 0 \\
Controls/anchors finite & 87,470 & 85,083 & -2,387 \\
Before 3-SD & 43,634 & 42,558 & -1,076 \\
After FFT 3-SD & 43,040 & 41,973 & -1,067 \\
After FPT 3-SD & 42,408 & 41,359 & -1,049 \\
After TOTAL 3-SD & 41,815 & 40,769 & -1,046 \\
Distinct regions & 3,570 & 3,496 & -74 \\
Participants & 29 & 29 & 0 \\
Articles & 64 & 64 & 0 \\
\bottomrule
\end{tabular}
\end{table}

The corrected final sample is a strict subset of the previous sample. Among the 1,046 previously retained observations that are now absent, 462 have nonfinite corrected frequency for the current bunsetsu and 571 have nonfinite corrected previous-bunsetsu frequency. These two groups overlap in 23 observations, so 1,010 unique observations fail the revised frequency-completeness test. The other 36 have both frequency values present but no longer pass the recalculated three-SD outcome thresholds. These are diagnostic partitions of the \emph{old final sample}, and are not identical to the sequential waterfall differences reported above. Neither zero-imputation nor model-dependent row removal was used. All reported statistical models use the resulting common sample.

\section{Comparison of Reader-History Methods}
\label{app:context}

\citet{mooneyho2026} develop a model of accessible information that includes dense and sparse fixation histories, stochastic accessibility, belief updates, and information gain. They evaluate Pythia-70M and ModernBERT on first fixation duration, gaze duration, forward reading time, pre-regression gaze duration, and regressive go-past time. Their predictor is anchored at first fixation for first fixation duration and at first-pass exit for the other outcomes; their evaluation uses ten-fold held-out predictive log likelihood. They emphasize masked-LM scoring for noncanonical histories.

In Experiment~3, I instead use the first-exposure bunsetsu sequence and four causal neural LMs, with no fitted forgetting mechanism. The predictor is fixed at first encounter for FFT, FPT, TOTAL, and revisit. The eight article-grouped folds test whether each matched pair of text and reader-history predictors improves prediction on new text. These differences in history, anchor, outcomes, and evaluation explain why the two studies answer complementary questions.

\section{Within-Group Variance Allocation}
\label{app:shapley}

\begin{figure}[!htbp]
\centering
\includegraphics[width=.98\columnwidth]{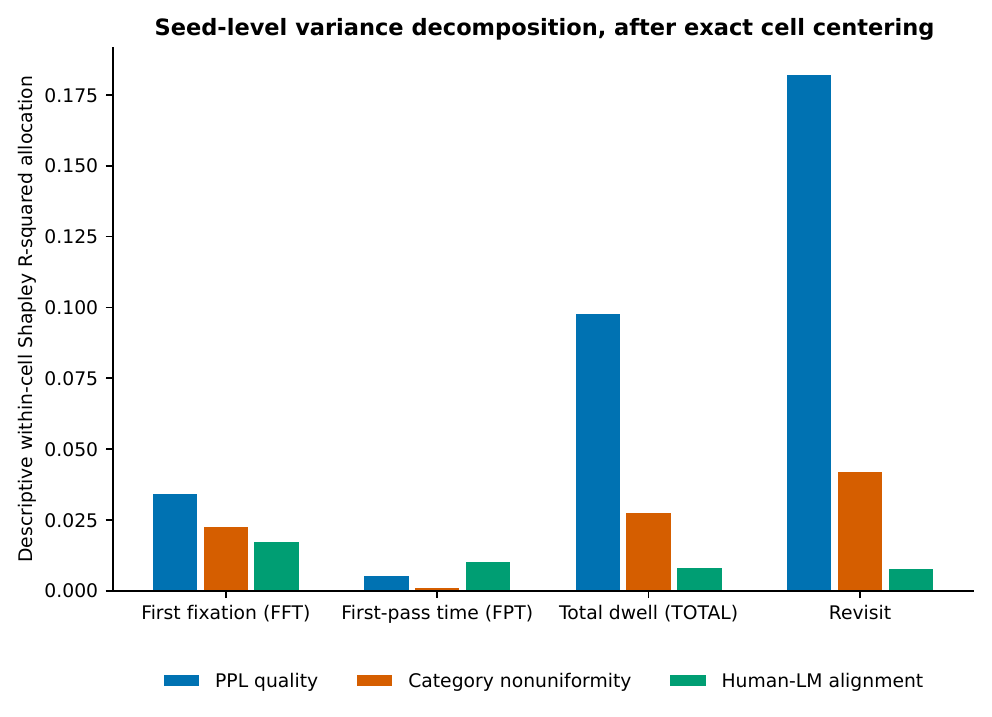}
\caption{Within-cell descriptive Shapley allocation for PPL quality, syntactic-category nonuniformity, and category-profile alignment after exact order-by-training-fraction conditioning. }
\label{fig:appendix-matched-shapley}
\end{figure}

The group-centered regressions in Experiment~1 include quality, category nonuniformity, and category-profile alignment. Because these predictors can correlate, I report a descriptive Shapley allocation of incremental $R^2$ in Figure~\ref{fig:appendix-matched-shapley}. The allocation averages the contribution of each predictor over possible orders of entry into the regression.

\end{document}